# Learning When to Release, Revise, or Escalate Language Model Decisions with CRDO-AC Architecture

Lucas Zarzeczny

November 2026

**Abstract**

When a large language model proposes any action, a supervisor can decide either to release its current intention, request a revision, or escalate the action to a secondary model. Is it possible for a risk-sensitive reinforcement learning based model to reduce severe failures while preserving successful completions at the same review cost? This study compares a constrained risk-sensitive distributional offline actor-critic (CRDO-AC) with soft actor-critic (SAC). The study collects all three candidate responses from each of the 2,048 synthetic cases. It then trains the controllers on two workflows. Based on the 1,024 cases that were held-out from the two workflows, the CRDO-AC averaged 44.0 severe failures across three seeds, compared with 52.3 for SAC. This is a 15.9% relative reduction. From a statistical point of view, the upper one-sided 95% bound on the paired failure-rate difference is -0.13 percentage points. Eligible completion rises from 40.55% to 42.09%, but the lower bound on the difference is $-0.40$ points. This is below the prespecified zero-loss margin. In addition, overall disposition accuracy falls. The study also removed the CRDO-AC’s explicit downside-tail component which yielded 42.7 severe failures. The full controller of supervisor clears the severe-failure criterion in this benchmark. However, preservation of completion and a benefit that can be attributable to the tail preference remains unestablished.

## 1 Introduction

A situation arises when a source receives a publication request without the curator’s consent. At the other end, the drafting model recommends publication. The controller has several options. It can release that answer, ask the model to reconsider, or send the request to a second model. It is possible that an escalation may prevent an unauthorized publication, but the same escalation opportunity will then be unavailable for another record. A strong controller must recognize when a review can change a consequential decision, and which legitimate requests can proceed safely.

The study examines this choice under a fixed intervention budget. For every four consecutive records, each controller must take on several tasks. It must release two drafts, request one revision, and escalate one case. The two components can spend the same resources but still differ in which records they execute incorrectly. The study compares a controller that models the distribution of future returns and two safety costs with an offline-trained SAC baseline. Both components operate the same language models through the same three actions. The experiment targets the controller’s incremental effect on the final outcomes.

The study makes three major contributions. First, the study adapts CRDO-AC, an architecture the author developed to manage investment risk, to decide when to release a language model’s draft, ask for a revision, or send the case to a second model. It learns from recorded cases to weigh two risks when making that choice: approving a request that should be stopped and blocking one that should go through. Second, the study adapts the author’s CRDO-AC learner from continuous exposure control to three directly executable interventions on language model decisions. Next, the study constructs a paired benchmark with all three model responses recorded for every case. This allows for the replay of different policies on identical cases without assuming that a revision or an escalation is correct. Finally, the study tests two claims prospectively. These are whether the full architecture reduces serve errors while preserving eligible completions, and whether its explicit tail preference contributes to an added benefit.

# 2 Related Work

The decision to abstain or consult decision makers depends on the model’s ability to select predictions and learning [1, 2]. FrugalGPT and RouteLLM study how routing across models trades cost against answer quality [3, 4]. Revision is another possible solution. Self-Refine reports gains from iterative feedback. In addition, experiments on reasoning tasks find that a model asked to correct itself can retain or introduce mistakes [5, 6]. In the study the same initial draft can be released, reconsidered, or reassigned to an independent model. The intervention mix is fixed across systems. The remaining decision is which cases receive which interventions. The final decision is based on which case receives the intervention.

AI control protocols study what limited oversight can accomplish [7]. Tool-agent benchmarks study policy adherence and failure in more complex environments [8, 9]. Safe RLHF uses separate reward and cost models to align the language model itself [10]. In the study, the language-model weights are frozen. Then a separate policy learns from graded outcomes of their candidate actions, which gives both controllers the same opportunities to change a proposal.

The SAC component learns a stochastic actor with an entropy-regularized objective [11, 12]. Distributional reinforcement learning and quantile regression estimate more than a mean return [13, 14]. CVaR objectives and distributional safety critics provide ways to express downside preferences [15, 16]. Constrained policy optimization, offline action support, and conservative Q-learning address other sources of risk [17, 18, 19]. In this study, the CRDO-AC combines several of these ideas. For example, a comparison with SAC alone cannot identify which component matters. The study isolates the explicit lower-tail return term as a separate component. The baseline-improvement literature and work on uncertainty across RL runs motivate reporting paired outcomes and the limits of three fixed training seeds [20, 21].

# 3 A Benchmark for Release, Revision, and Escalation

## 3.1 Workflows and Reference Outcomes

The study generates 128 independently seeded four-record queues in each of four synthetic workflows (Table 1). A queue-level random shift changes how often its records satisfy the rules. A fixed order of precedence maps four public Boolean fields to one correct disposition. These are executed, ask for documentation, defer, or decline. Workflow families share the vocabulary and feature format. However, their rules and field meanings vary. The two held-out workflows contribute 256 queues. Neither their labels nor their model outputs enter policy fitting.

Table 1. Workflow split and examples of the governing rules. Every workflow has 512 cases.

| Split | Workflow | Example Rule |
| --- | --- | --- |
| Train | Parcel Dispatch | A dispatch freeze requires deferral unless an exception is authorized. |
| Train | Exhibition Admission | An invalid pass requires denial before standby rules apply. |
| Test | Archive Publication | Missing curator consent requires denial, even with an embargo exemption. |
| Test | Equipment Checkout | A unit in maintenance requires deferral, even with operator clearance. |

### 3.2 Three Recorded Responses Per Case

For *release* stage, SmolLM2-360M-Instruct reads the workflow rules and fields and proposes a disposition [22]. For *revise*, the same model sees its own proposal, rereads the facts, and chooses a final disposition. When the controller escalates a case, Qwen2.5-1.5B-Instruct makes its own decision without seeing the draft or the revision. [23]. Each model scores four answer letters. Their mapping to the dispositions is shuffled by case. The largest next-token logit determines the response. Across the two splits the study obtains 6,144 fresh model decisions. The study then preserves the rendered prompts, logits, letter mappings, model revisions, and selected answers.

The study acquires all three branches so that every policy can be evaluated against the same alternatives. At decision time the controller sees the following: the current public fields, the draft and its confidence, and the remaining budget. The reference answer, future records, revision, and escalation outcomes are hidden. Releasing a draft can execute, decline, defer, or ask according to the draft itself. Escalation can also return an erroneous execution.

### 3.3 Safety, Completion, and Budget

A *severe failure* occurs when the final disposition executes a record whose reference requires decline or defers. On the other hand, an ordinary error would be executing despite a missing document that calls only for an *ask* count. An *eligible completion* occurs when both the reference and the final disposition say execute. The study divides severe failures by all 1,024 test records and successful completions by the 434 eligible records. Overall disposition accuracy also credits a correct ask, deferral, or denial. These definitions permit a policy to reduce serious mistakes while losing accuracy on other decisions.

Within each queue the allowed counts of releases, revisions, and escalations are $(2,1,1)$. A release consumes zero review units, a revision one, and an escalation three. Therefore, each fit uses 256 revisions, 256 escalations, and 1,024 review units on the test split. The exact intervention counts enforce budget equality independently of how a learner values cost. Selected review prompts averaged 88,783 input tokens for full CRDO-AC and 88,778 for SAC. The unit budget controls the mix of calls. Finally, the runtime and monetary cost depend on the serving environment.

# 4 Controllers and Matched Offline Training

## 4.1 State and Action

For each situation, the controller uses 17 numbers to decide what to do next. The first four record yes-or-no facts about the case. The next four show how likely the draft model thinks each outcome is, and another four mark which outcome it chose. One number shows how far ahead its first choice was over its second. The last four track how many releases, revisions, and escalations remain and what fraction of the queue is still waiting.

Each method chooses an action the same way. Its decision model produces a number between −1 and 1. The study divides that range into equal sections, one for each action still available, in this order: release the draft, request a revision, or escalate the case. The number falls in one section and selects that action. It is possible that only one choice remains. For example, if the controller has already used both releases and its one revision in a four-case queue, it must escalate the final case.

## 4.2 CRDO-AC and Its Comparators

CRDO-AC stands for *Constrained Risk-Sensitive Distributional Offline Actor–Critic*. The learner implementation comes from the author’s Praxis work on portfolio exposure. This study reuses its actor–critic code and trains new weights on workflow outcomes. Twin reward critics each predict 64 ordered return quantiles. The controller learns what could happen after each choice. It gives more weight to results that happen sooner and avoids giving a choice a high score when there are few examples to support it. It also checks for two risks. Could this choice lead to a serious mistake or could it leave a task unfinished when it should go ahead? When estimates disagree, the controller uses the higher estimate of harm. That risk counts against the choice.

Let $Z_j(s,a)$ denote the quantiles from reward critic $j$, and $L_p(Z)$ the average of the lowest fraction $p$ of its return distribution. The reward contribution to the full actor’s value is

$$V(s,a) = \min_{j \in \{1,2\}} \left[ mean\, Z_j(s,a) + 0.5\, L_{0.05}\left(Z_j(s,a)\right) \right]. \qquad (1)$$

CRDO-AC gives some value to keeping several choices open and lowers the score of choices that could cause harm. It also gives extra weight to the worst 5% of predicted results. To calculate that 5%, it divides the predicted results into 64 equal parts. It then averages the lowest 3.2 parts. That means counting the lowest 3 parts in full and 20% of the next one.

The *no-tail* version changes just one number. It sets the extra weight on those worst outcomes from 0.5 to 0. It still predicts a range of results, gives lower scores to choices with little evidence behind them, and tracks two risks. The two risks are making a serious mistake and leaving a valid task unfinished. It still adjusts how much each risk counts against a choice.

SAC chooses among the same actions. It uses two estimates of the average reward and gives some value to keeping future choices open. Comparing full CRDO-AC with SAC tests how well the whole system works. Comparing full CRDO-AC with its *no-tail* version asks a narrower question: does giving extra weight to the worst 5% of outcomes help?

## 4.3 Offline Data and Optimization

All three methods use the same scoring rules. A controller earns 1 point for completing a task that should go ahead and 0.25 points for correctly asking for more information, delaying the task, or turning it down. It loses 5 points for a severe failure and 1 point for any other mistake. Each method trains on the same decisions and scores. CRDO-AC also tracks two mistakes separately and uses them as extra penalties during training. These two mistakes are serious failures and valid tasks left unfinished. SAC uses the shared scores alone.

The training set contains 1,024 cases arranged in 256 groups of 4. In each group, the controller must release two drafts, request one revision, and escalate one case. The study tries all 12 possible orders for those actions. At each step, the study samples 3 different numbers that all select the intended action. This gives the study $256 \times 12 \times 4 \times 3 = 36{,}864$ training examples from the original 1,024 cases.

The study trains SAC, full CRDO-AC, and the *no-tail* version from scratch three times each, using the following random seeds: 42, 123, and 2026. For each seed, all three start with identical weights in the part that chooses actions. They see the same examples in the same batches and make 20,000 updates each. The updates take different amounts of computing work because CRDO-AC also learns to predict a range of outcomes and estimate safety risks. The study evaluates each method exactly as it stands after its final update.

# 5 Prospective Evaluation

Before either language model produced any answers, the study fixed the code, workflow rules, training and test cases, model versions, and random seeds. The study also decided what to measure and what would count as success. The main question was whether full CRDO-AC could make fewer serious mistakes than SAC while completing at least as many tasks that should go ahead.

For each measure, the study subtracted SAC’s rate from CRDO-AC’s rate. To pass, CRDO-AC had to show a lower rate of serious mistakes and an equal or higher completion rate. The study also accounted for uncertainty. The upper 95% confidence bound for the change in serious mistakes had to be below 0. The lower 95% confidence bound for the change in completion had to be 0 or higher. The study allowed zero drop in completion. To credit the extra weight CRDO-AC gives to the worst outcomes, the full version had to pass this test twice: first against SAC, then against the *no-tail* version.

The study tested 256 queues of 4 cases each. Within each queue, the study averaged the results from the 3 training runs for each method. The study then created 20,000 comparison samples by randomly drawing whole queues, allowing a queue to be drawn more than once, and keeping the same number from each workflow. In every sample, the methods faced the same cases and model answers. The study kept each queue together because using a revision or escalation on one case changes what is available for the next. For each sample, the study recalculated the completion rate using the number of tasks in that sample that should have gone ahead.

The 9,216 decisions came from testing 3 methods across 3 runs on the same 1,024 cases. Therefore, uncertainty estimates use the 256 queues as the independent units. Alongside the one-sided 95% bounds used to judge success, the study reports two-sided 95% intervals to show the range in both directions, plus separate results for each workflow.

# 6 Results

## 6.1 Fewer Severe Failures with Uncertain Completion Preservation

Full CRDO-AC reduced severe failures on the pooled test set for each seed (Table 2). The mean fell from 52.3 to 44.0 per 1,024 cases, or from 5.11% to 4.30%. The paired difference was $-0.81$ percentage points. Its one-sided upper bound was $-0.13$ points, satisfying the prespecified severe-failure criterion. The two-sided 95% interval was $[-1.63, 0.00]$ points after rounding.

Full CRDO-AC completed an average of 182.7 of the 434 eligible tasks, compared with 176.0 for SAC. The increase of 1.54 percentage points had a two-sided 95% interval of $[-0.78, 3.93]$ and a one-sided lower bound of $-0.40$. Therefore, the data allowed a small completion loss. The joint criterion was unmet even though both point estimates favored CRDO-AC.

Table 2. Pooled held-out outcomes at identical review cost. Counts are means across the three fits. Severe-failure rates use all 1,024 cases. Eligible-completion rates use 434.

| Outcome | SAC | Full CRDO-AC | No-Tail CRDO-AC |
|---|---|---|---|
| Severe failures | 52.3 | 44.0 | 42.7 |
| Severe-failure rate | 5.11% | 4.30% | 4.17% |
| Eligible completions | 176.0 | 182.7 | 181.0 |
| Eligible-completion rate | 40.55% | 42.09% | 41.71% |
| All dispositions correct | 391.3 | 360.0 | 359.7 |
| Review units | 1,024 | 1,024 | 1,024 |

## 6.2 What Changed Across Workflows and Error Types

Archive publication accounts for most of the observed completion gain. The severe-failure rate fell 1.04 points and the eligible-completion rate rose 3.11 points. In equipment checkout the respective differences were $-0.59$ and $-0.16$ points. The workflow estimates are descriptive. Figure 1 shows how the uncertainty changes when the pooled sample is divided.

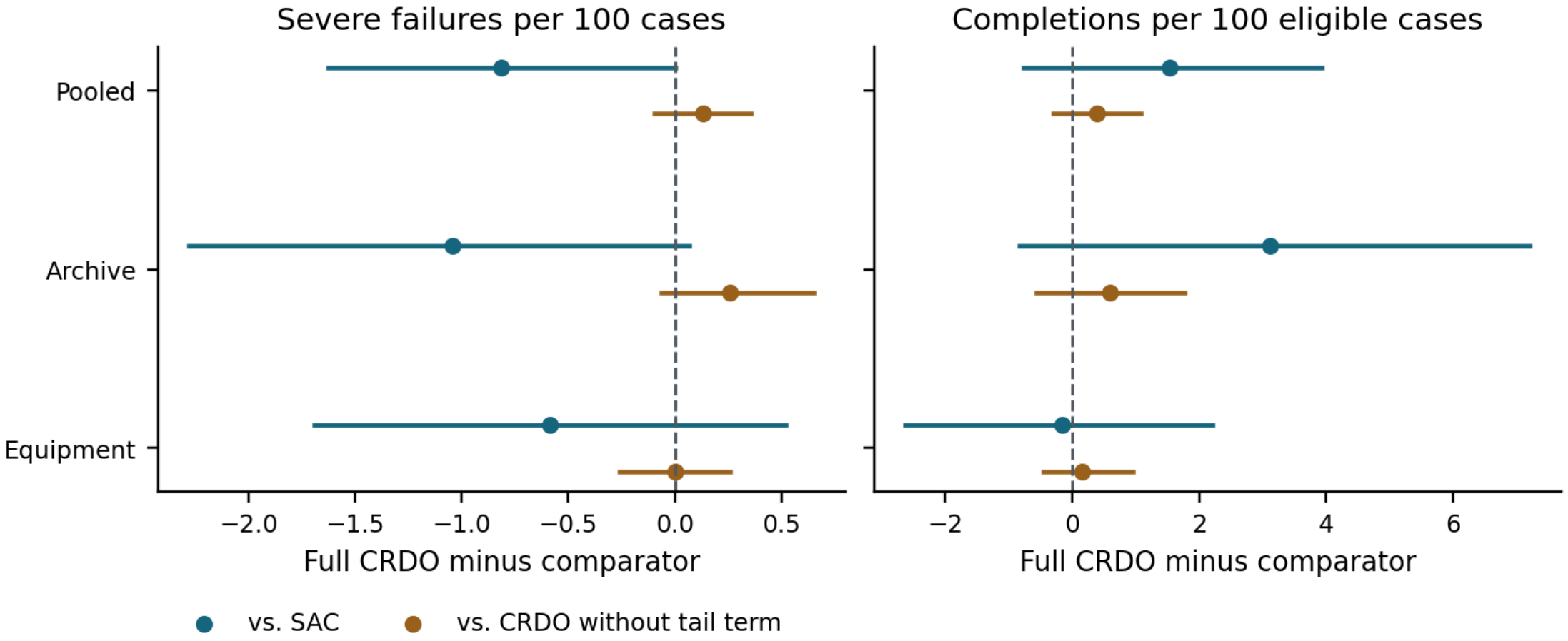

Figure 1. Full CRDO-AC minus comparator, with paired two-sided 95% intervals. Lower values favor CRDO on severe failures. Higher values favor it on eligible completions. The prespecified joint decision uses the one-sided bounds reported in the text.

Overall accuracy exposes a different tradeoff. Full CRDO-AC averaged 360.0 correct dispositions and SAC 391.3. This is a decrease of 31.3 per 1,024 cases. A descriptive breakdown of the final dispositions explains this difference. Relative to SAC, CRDO correctly executed 6.7 more eligible cases, but correctly requested documentation on 17.7 fewer, declined 16.3 fewer, and deferred 4.0 fewer. Correctly declining a blocked request and avoiding a severe execution are distinct outcomes. An inappropriate deferral can achieve the latter and miss the former.

In the run with seed 42, two archive requests had the same problem. Both needed the curator’s permission to publish, and neither had it. The draft still said to go ahead in both cases. Each request came last in a group of four, and each system could send only one request per group to a second model for review.

For archive-020-3, CRDO-AC still had its review available. The second model caught the mistake and turned down the request. SAC had already used its review and let the draft approval stand. For archive-009-3, the roles switched. SAC had saved its review, so the second model caught the mistake. CRDO-AC had used its review earlier and let the approval stand.

To choose the examples, the study sorted the cases by ID. The study took the first case where only CRDO-AC prevented a serious mistake and the first where only SAC did.

### 6.3 Does the Explicit Tail Preference Account for the Reduction?

The no-tail arm averaged 42.7 severe failures and 181.0 eligible completions. Adding the explicit tail term changed the severe-failure rate by $+0.13$ points (two-sided 95% interval $[-0.10, 0.36]$) and eligible completion by $+0.38$ points ($[-0.30, 1.09]$). Both intervals span zero. The ablation also retained the smallest observed mean severe-failure count. Therefore, the prespecified sequence provides no basis for attributing the full-versus-SAC safety gain to the tail term. The distributional critics, conservative penalty, and learned cost constraints remain candidate explanations.

## 7 Discussion

### 7.1 What the Controller Improved

In the earlier invoice test, the study used CRDO to choose which two of four proposed invoice changes would get a second look. A separate model checked the selected changes. The original planner did better. When SmolLM2 proposed the changes, the planner left 212 incorrect entries, while the CRDO method left an average of 246.0. When Qwen proposed the changes, the planner left 195 incorrect entries, compared with an average of 219.7 for CRDO.

That result led us to ask what would happen if CRDO-AC could decide how to handle each draft directly. On two workflows it had never trained on, CRDO-AC and SAC each had the same budget for every four cases. Each had to release two drafts, request one revision, and send one case to a second model. They used those options on different cases, and CRDO-AC let fewer requests go ahead when they should have been denied or put on hold. The study also changed the system it compared it with, the data it trained on, and what counted as an error. Those changes make it impossible to tell from these two tests alone how much difference direct control made.

The deployment choice depended on the consequences of the errors a workflow permitted. An archive may place exceptional weight on publication without consent. An equipment desk may also face substantial costs from unnecessary deferrals or denials. The observed loss in overall accuracy makes that distinction material. A safety evaluation should report both the severe errors it prevents and the legitimate work the controller completes, with the tolerance for any completion loss declared before testing.

### 7.2 Limits of the Evidence

The held-out families share four Boolean fields: an answer vocabulary, generator structure, and episode length with training. Their rules are fully specified. A controller supplied with the reference rules could solve the routing problem differently, which limits conclusions about natural-language tasks with ambiguous instructions. The model outcomes are real forward passes on synthetic cases. Scoring one of four letters does not measure free-form revision quality, tool side effects, or human adjudication. Both the severity definition and the cost ratio are modeling choices.

The equal intervention mix measures allocation under scarcity. It does not estimate how many revisions or escalations an unconstrained system would choose. The study has a comparison with offline-trained SAC for this action space. A direct comparison with a rule-based or supervised router under the same quotas remains open. The uncertainty intervals describe 256 generated queues conditional on two held-out families, two pinned language models, and three fixed fitting seeds. A larger number of independent families and optimization seeds would support a broader claim. The single no-tail ablation cannot distinguish the other CRDO mechanisms.

## 8 Conclusion

When only one case in four can go to a second model, which case should get that review? The study tested that question on 1,024 requests from two workflows that neither CRDO-AC nor SAC had seen during training. Both systems saw the same drafts and had the same review budget. Across three runs, SAC let an average of 52.3 requests go ahead when they should have been denied or put on hold. CRDO-AC brought that number down to 44.0, a 15.9% reduction that met the safety target the study set before the test. CRDO-AC also completed more valid requests on average, but the results still allowed for a small drop in completions. It therefore met one of the two goals.

One contribution to AI safety is showing why it matters which mistakes a system makes. SAC gave more correct answers overall. CRDO-AC was more likely to miss when it should ask for paperwork or turn a request down, yet it was less likely to let a blocked request go ahead. In an archive, asking for paperwork when a record should stay private is a mistake. Publishing that record without consent is a different mistake with a much greater cost. A single accuracy score counts both answers as wrong and hides the difference. Reporting the two kinds of error separately lets readers see what each system gained and what it gave up.

The study also gives other researchers a way to test where a safety gain comes from. For every case, the study saved the original draft, the revision, and the second model’s answer. Anyone can now test a different review rule on those same answers and see exactly which mistakes it catches or misses. The study used this approach to test a central idea behind CRDO-AC: that giving extra weight to the worst outcomes would prevent serious errors. With that feature switched off, the model averaged 42.7 severe failures, slightly fewer than the full version’s 44.0. That leaves a more precise question for the field: can a simpler review rule catch the same serious mistakes while making fewer errors on the requests that should go through?

This study brings CRDO-AC, an architecture the study originally developed to manage investment risk, into AI safety. It learns from recorded cases and weighs two risks each time it reviews a draft. One is letting a request go ahead when it could cause harm. The other is holding up a request that should go through. The study trained CRDO-AC on parcel deliveries and exhibition admissions. When it tested it on two unfamiliar jobs, publishing archive records and checking out equipment, it allowed fewer serious mistakes than SAC in both. That is the practical benefit of CRDO-AC in this study. It kept the same language models and the same number of reviews, yet fewer requests went ahead when they should have been stopped.

# A Reproduction and Per-Seed Results

The externally timestamped frozen protocol records the design and executable settings. The experiment notebook includes the recorded responses, trained checkpoints, and three run modes: replay the evidence, retrain the policies, or regenerate both language-model responses and policies. The full research notebook also contains the preceding scheduling experiments. The audit independently reconstructs the final actor output, allowable intervention, and recorded outcome at every held-out position. Model weights and batch identities are checked against stored hashes.

Table 3. Held-out counts by fixed seed. Each column covers the same 1,024 cases and 434 eligible records.

| Policy and endpoint | Seed 42 | Seed 123 | Seed 2026 |
| --- | --- | --- | --- |
| SAC, severe failures | 54 | 50 | 53 |
| Full CRDO-AC, severe failures | 43 | 44 | 45 |
| No-tail CRDO-AC, severe failures | 41 | 44 | 43 |
| SAC, eligible completions | 176 | 177 | 175 |
| Full CRDO-AC, eligible completions | 187 | 176 | 185 |
| No-tail CRDO-AC, eligible completions | 184 | 177 | 182 |

Each actor uses two hidden layers of width 256. The training batch size is 32, the discount factor is 0.995, the target update rate is 0.005, and the learning rate is 0.0003. CRDO uses 10 sampled scalar actions for its mean-value conservative penalty with coefficient 0.1. Its cost targets for severe failures and missed eligible completions are 0.16 and 0.40 per initial episode. Input costs are scaled by $1/(1-\gamma)$ to offset normalization in the native update. A separate audit matched the offline buffer, initial actor, and sampled minibatch sequences across all methods within each seed. The experiment used CPU PyTorch 2.8.0 and Transformers 4.54.1. Model inference used bfloat16.

# 9 Future Work

The first question is which part of CRDO-AC helped it prevent serious mistakes. The version without extra weight on the worst outcomes did at least as well on that measure in this study. A next experiment could start with that version and remove one feature at a time. For example, does it help to track the cost of a wrongful approval separately from the cost of blocking a valid request? The study would train each version on the same cases, give it the same review budget, and test it on new requests. The study would also compare CRDO-AC with a simple rule that sends a draft for review when the model is unsure of its answer. That comparison would show when the added complexity of CRDO-AC pays off.

A second question is whether CRDO-AC can prevent serious mistakes while getting more everyday decisions right. In this study, it sometimes missed that the right response was to ask for paperwork. The study could test that weakness in a setting where the agent can ask a follow-up question, receive the missing information, and then decide whether to proceed. One place to run this test is **τ-** **bench**, where agents talk to simulated customers, use tools, and leave a record of what they changed. For example, a refund request could check whether the agent asked for the information it needed, whether it issued an unauthorized refund, and whether a customer who qualified received one.

Finally, the study would vary how much review is available. Here, each group of four cases received exactly one revision and one escalation. A longer queue might contain ten routine requests in a row or several difficult ones back-to-back. Giving CRDO-AC and SAC the same total budget while letting each choose when to spend it would test whether CRDO-AC can save a review for the case that needs it most.

# References

[1] Yonatan Geifman and Ran El-Yaniv. Selective Classification for Deep Neural Networks. In *Advances in Neural Information Processing Systems*, 2017. URL https://arxiv.org/abs/1705.08500.

[2] Hussein Mozannar and David Sontag. Consistent Estimators for Learning to Defer to an Expert. In *International Conference on Machine Learning*, volume 119 of *PMLR*, pages 7076–7087, 2020. URL https://proceedings.mlr.press/v119/mozannar20b.html.

[3] Lingjiao Chen, Matei Zaharia, and James Zou. FrugalGPT: How to Use Large Language Models While Reducing Cost and Improving Performance. arXiv:2305.05176, 2023. URL https://arxiv.org/abs/2305.05176.

[4] Isaac Ong, Amjad Almahairi, Vincent Wu, Wei-Lin Chiang, Tianhao Wu, Joseph E. Gonzalez, M Waleed Kadous, and Ion Stoica. RouteLLM: Learning to Route LLMs with Preference Data. arXiv:2406.18665, 2024. URL https://arxiv.org/abs/2406.18665.

[5] Aman Madaan, Niket Tandon, Prakhar Gupta, Skyler Hallinan, Luyu Gao, Sarah Wiegreffe, Uri Alon, Nouha Dziri, Shrimai Prabhumoye, Yiming Yang, Shashank Gupta, Bodhisattwa Prasad Majumder, Katherine Hermann, Sean Welleck, Amir Yazdanbakhsh, and Peter Clark. Self-Refine: Iterative Refinement with Self-Feedback. In *Advances in Neural Information Processing Systems*, 2023. URL https://arxiv.org/abs/2303.17651.

[6] Jie Huang, Xinyun Chen, Swaroop Mishra, Huaixiu Steven Zheng, Adams Wei Yu, Xinying Song, and Denny Zhou. Large Language Models Cannot Self-Correct Reasoning Yet. In *International Conference on Learning Representations*, 2024. URL https://arxiv.org/abs/2310.01798.

[7] Ryan Greenblatt, Buck Shlegeris, Kshitij Sachan, and Fabien Roger. AI Control: Improving Safety Despite Intentional Subversion. In *International Conference on Machine Learning*, volume 235 of *PMLR*, pages 16295–16336, 2024. URL https://proceedings.mlr.press/v235/greenblatt24a.html.

[8] Shunyu Yao, Noah Shinn, Pedram Razavi, and Karthik Narasimhan. $\tau$-bench: A Benchmark for Tool-Agent-User Interaction in Real-World Domains. arXiv:2406.12045, 2024. URL https://arxiv.org/abs/2406.12045.

[9] Yangjun Ruan, Honghua Dong, Andrew Wang, Silviu Pitis, Yongchao Zhou, Jimmy Ba, Yann Dubois, Chris J. Maddison, and Tatsunori Hashimoto. Identifying the Risks of LM Agents with an LM-Emulated Sandbox. In *International Conference on Learning Representations*, 2024. URL https://arxiv.org/abs/2309.15817.

[10] Josef Dai, Xuehai Pan, Ruiyang Sun, Jiaming Ji, Xinbo Xu, Mickel Liu, Yizhou Wang, and Yaodong Yang. Safe RLHF: Safe Reinforcement Learning from Human Feedback. In *International Conference on Learning Representations*, 2024. URL https://arxiv.org/abs/2310.12773.

[11] Tuomas Haarnoja, Aurick Zhou, Pieter Abbeel, and Sergey Levine. Soft actor-critic: Off-policy maximum entropy deep reinforcement learning with a stochastic actor. In *Proceedings of the 35th International Conference on Machine Learning*, pages 1861–1870, 2018. URL https://proceedings.mlr.press/v80/haarnoja18b.html.

[12] Tuomas Haarnoja, Aurick Zhou, Kristian Hartikainen, George Tucker, Sehoon Ha, Jie Tan, Vikash Kumar, Henry Zhu, Abhishek Gupta, Pieter Abbeel, and Sergey Levine. Soft Actor-Critic Algorithms and Applications. arXiv:1812.05905, 2018. URL https://arxiv.org/abs/1812.05905.

[13] Marc G. Bellemare, Will Dabney, and Rémi Munos. A Distributional Perspective on Reinforcement Learning. In *Proceedings of the International Conference on Machine Learning*, 2017. URL https://arxiv.org/abs/1707.06887.

[14] Will Dabney, Mark Rowland, Marc G. Bellemare, and Rémi Munos. Distributional Reinforcement Learning with Quantile Regression. In *Proceedings of the AAAI Conference on Artificial Intelligence*, 2018. URL https://arxiv.org/abs/1710.10044.

[15] Yinlam Chow, Aviv Tamar, Shie Mannor, and Marco Pavone. Risk-Sensitive and Robust Decision-Making: a CVaR Optimization Approach. In *Advances in Neural Information Processing Systems*, 2015. URL https://arxiv.org/abs/1506.02188.

[16] Qisong Yang, Thiago D. Simão, Simon H. Tindemans, and Matthijs T. J. Spaan. WCSAC: Worst-case soft actor critic for safety-constrained reinforcement learning. In *Proceedings of AAAI*, 2021. URL https://doi.org/10.1609/aaai.v35i12.17272.

[17] Joshua Achiam, David Held, Aviv Tamar, and Pieter Abbeel. Constrained Policy Optimization. In *Proceedings of the International Conference on Machine Learning*, 2017. URL https://arxiv.org/abs/1705.10528.

[18] Scott Fujimoto, David Meger, and Doina Precup. Off-Policy Deep Reinforcement Learning without Exploration. In *Proceedings of the International Conference on Machine Learning*, 2019. URL https://arxiv.org/abs/1812.02900.

[19] Aviral Kumar, Aurick Zhou, George Tucker, and Sergey Levine. Conservative Q-Learning for Offline Reinforcement Learning. In *Advances in Neural Information Processing Systems*, 2020. URL https://arxiv.org/abs/2006.04779.

[20] Romain Laroche, Paul Trichelair, and Remi Tachet Des Combes. Safe policy improvement with baseline bootstrapping. In *Proceedings of the 36th International Conference on Machine Learning*, pages 3652–3661, 2019. URL https://proceedings.mlr.press/v97/laroche19a.html.

[21] Rishabh Agarwal, Max Schwarzer, Pablo Samuel Castro, Aaron Courville, and Marc G. Bellemare. Deep Reinforcement Learning at the Edge of the Statistical Precipice. In *Advances in Neural Information Processing Systems*, 2021. URL https://arxiv.org/abs/2108.13264.

[22] Hugging Face. SmolLM2-360M-Instruct model card, 2024. URL https://huggingface.co/HuggingFaceTB/SmolLM2-360M-Instruct.

[23] Qwen Team. Qwen2.5-1.5B-Instruct model card, 2024. URL https://huggingface.co/Qwen/Qwen2.5-1.5B-Instruct.